\documentclass[10pt,twocolumn]{article}

\usepackage[utf8]{inputenc}
\usepackage[T1]{fontenc}
\usepackage[letterpaper,top=0.82in,bottom=0.82in,left=0.72in,right=0.72in,columnsep=0.25in]{geometry}
\usepackage{times}
\usepackage{microtype}
\usepackage{graphicx}
\usepackage{booktabs}
\usepackage{colortbl}
\usepackage{xcolor}
\usepackage{amsmath}
\usepackage{amssymb}
\usepackage{mathtools}
\usepackage{amsthm}
\usepackage{algorithm}
\usepackage{algorithmic}
\usepackage[round,authoryear]{natbib}
\usepackage[font=small,labelfont=bf]{caption}
\usepackage{hyperref}
\usepackage[capitalize,noabbrev]{cleveref}

\definecolor{navy}{HTML}{1E3246}
\definecolor{citeblue}{HTML}{1A4B84}
\definecolor{vecdhl}{HTML}{EBF2FA}
\definecolor{vecdsoft}{HTML}{F3F8F7}

\hypersetup{
  colorlinks=true,
  linkcolor=citeblue,
  citecolor=citeblue,
  urlcolor=citeblue,
  pdftitle={Closing the Quantization Gap at Runtime: Online Error Compensation and Dynamic Precision for MoE Speculative Decoding},
  pdfauthor={Youhuizi Li, Jiapeng Zhou, Yuyu Yin, Yichen Li},
  pdfsubject={Preprint}
}

\theoremstyle{plain}
\newtheorem{proposition}{Proposition}[section]

\newcommand{\granite}{\texttt{Granite-3.1-3B-\allowbreak A800M-\allowbreak Instruct}}

\begin{document}

\twocolumn[{%
\begin{center}
  {\fontsize{15.5}{19}\selectfont\bfseries Closing the Quantization Gap at Runtime: Online Error Compensation\\[3pt]
    and Dynamic Precision for MoE Speculative Decoding}\\[11pt]
  {\large\bfseries Youhuizi Li\textsuperscript{*},\; Jiapeng Zhou,\; Yuyu Yin,\; Yichen Li}\\[5pt]
  {\normalsize Hangzhou Dianzi University, Hangzhou, China}\\[2pt]
  {\normalsize\texttt{\{huizi, jpz\}@hdu.edu.cn}}
\end{center}
\vspace{8pt}
}]

\begingroup
\renewcommand\thefootnote{}\footnote{\textsuperscript{*}Corresponding author.}
\addtocounter{footnote}{-1}
\endgroup

\begin{abstract}
Quantized self-speculative decoding accelerates Mixture-of-Experts (MoE) language models by drafting with low-bit routed experts and verifying in parallel with full-precision weights, yet low-bit quantization sharply degrades mean accepted length $E[\tau]$.
Through a layer- and component-level diagnostic study on \granite{}, we show that after sharing verified target KV caches, roughly $90\%$ of the remaining acceptance gap arises from numerical expert output error rather than routing mismatch, while strong prompt-to-prompt expert shift (cross-prompt Top-12 Jaccard $0.46$) limits offline static mixed-precision schemes.
We introduce two calibration-free runtime mechanisms that exploit structure native to MoE self-speculative decoding:
(i) \textbf{VECD-MoE}, which uses verified target observations inside each expert's routing cone to maintain a per-request, dual-linear low-rank compensator over SwiGLU \texttt{gate\_up} and \texttt{down} projections with zero permanent extra weight bits, realized via either pre-solved ridge regression (\texttt{VECD-Dual}) or an inversion-free orthogonal online LoRA (\texttt{VECD-GS}); and
(ii) \textbf{Dynamic Tiered Precision}, a calibration-free runtime framework that reallocates equal bit budgets across routing ranks or speculative step depths.
Under strict lossless verification ($\gamma=6$), VECD-MoE cuts draft-to-target KL divergence by $48\%$--$50\%$, outperforms out-of-sample static mixed-precision baselines across greedy ($T=0.0$) and stochastic ($T=0.6$) decoding, stacks orthogonally onto stronger 4-bit and 3-bit quantizers (4-bit exceeding uniform 5-bit; 3-bit exceeding uniform 4-bit), and generalizes cleanly to unseen prompts.
To acquire exact same-input quantization residuals without extra weight memory traffic, we design a fused dual-output Triton verification kernel that emits both BF16 outputs and exact residuals from a single weight read at $0.987\times$ standard BF16 verification latency ($1.84\times$ faster than two-pass evaluation).
\end{abstract}

\section{Introduction}
\label{sec:intro}

Autoregressive decoding of sparse Mixture-of-Experts (MoE) language models is fundamentally bounded by weight memory traffic: even though each token activates only top-$k$ out of $E$ experts per layer, low-batch serving must stream routed expert parameters from high-bandwidth memory (HBM) at every step. Quantized self-speculative decoding alleviates this bottleneck without training a separate draft network by drafting $\gamma$ tokens with low-bit experts and verifying them in parallel with the native BF16 model, guaranteeing mathematically identical output distributions \citep{leviathan2023fast,chen2023accelerating,zhao2025qspec,wang2025moespeq}.

In practice, low-bit quantization of routed experts severely weakens draft-to-target alignment. On \granite{} (32 MoE layers, 40 experts top-8, $\gamma=6$), symmetric group-128 round-to-nearest (RTN) drops mean accepted length $E[\tau]$ from $5.37$ (BF16) to $3.76$--$3.83$ at 4 bits and $2.07$ at 3 bits, inducing frequent rollbacks that erode the bandwidth advantage of quantized drafting \citep{ma2026opqspec}. Prior efforts attack quantization loss via offline post-training quantization (PTQ) or offline static mixed-precision bit allocation \citep{frantar2023gptq,lin2024awq,hu2025moequant,fu2025eaquant,chen2026proquant}. Our diagnostic analysis (\cref{sec:diag}) reveals two structural limits of offline static compression in MoE self-speculative decoding:
\begin{enumerate}\itemsep2pt\parskip0pt\topsep3pt
  \item \textbf{Expert output numerical error dominates over routing mismatch.} Once drafts share the target's verified BF16 KV cache, injecting a 32-layer exact Target Routing Oracle adds only $+0.12$ to $E[\tau]$ ($4.29 \to 4.41$). Nearly $90\%$ of the remaining gap to BF16 ($5.37$) stems from smooth, layer-wide numerical error in quantized expert outputs ($31\%$--$38\%$ relative $L_2$ across layers 1--30).
  \item \textbf{Cross-prompt expert shift limits static bit allocation.} Pairwise Top-12 expert Jaccard across prompts is only $0.463$. Static offline precision assignments overfit calibration prompt distributions and lose much of their advantage out of sample, particularly when target KV caches are shared.
\end{enumerate}

\begin{figure*}[t]
  \centering
  \includegraphics[width=0.96\textwidth]{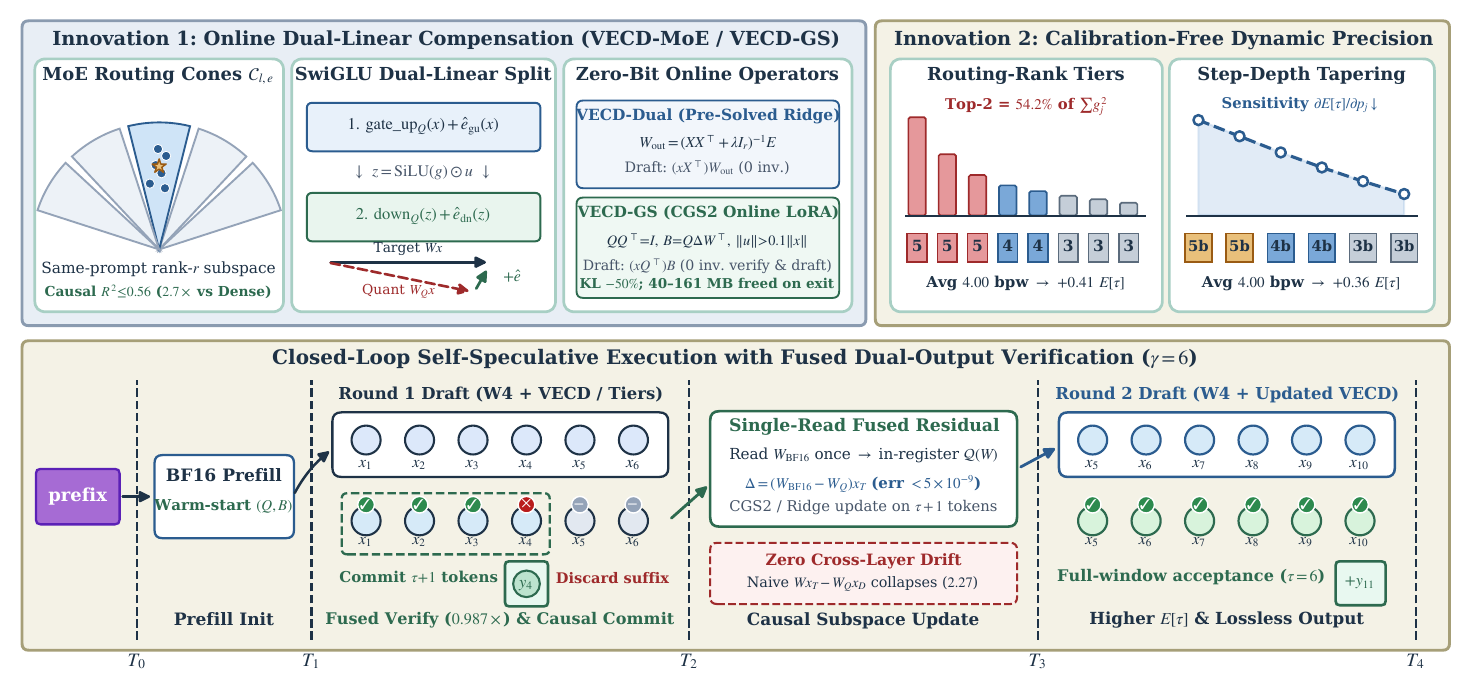}
  \caption{Framework overview. \textbf{Top-left (Innovation 1):} MoE routers restrict each expert's per-prompt activations to a narrow routing cone $\mathcal{C}_{l,e}$; splitting SwiGLU into \texttt{gate\_up} and \texttt{down} linear sub-operators enables ephemeral rank-$r$ online compensation via pre-solved ridge (\texttt{VECD-Dual}) or inversion-free CGS2 orthogonal online LoRA (\texttt{VECD-GS}) with zero permanent extra weight bits. \textbf{Top-right (Innovation 2):} Calibration-free dynamic tiered precision reallocates an equal bit budget along sorted routing ranks (\texttt{Rank-Dyn}) or speculative step depths (\texttt{Step-Taper}). \textbf{Bottom:} Closed-loop execution with a single-read fused dual-output Triton verification kernel ($0.987\times$ BF16) that updates buffers strictly on the $\tau+1$ committed tokens.}
  \label{fig:overview}
\end{figure*}

Yet MoE self-speculative decoding exposes two underused runtime signals. First, every MoE router partitions $\mathbb{R}^H$ into $E$ narrow polyhedral \emph{routing cones}; activations hitting expert $e$ within a request cluster inside a low-dimensional subspace, while target prefill and every verification pass already evaluate exact BF16 expert outputs. Second, per-token routing weights and draft step indices provide instant, calibration-free importance signals: top-2 routed experts carry $54.2\%$ of squared gate-weight energy per token, and earlier speculative steps govern the survival of the entire draft chain.

We exploit these runtime properties through two complementary, calibration-free mechanisms (\cref{fig:overview}):
\begin{itemize}\itemsep2pt\parskip0pt\topsep3pt
  \item \textbf{Online Verification-Elicited Expert Error Compensation (\texttt{VECD-MoE}).} Without training, calibration data, or permanent extra weight bits, we decouple each SwiGLU expert into its two linear projections (\texttt{gate\_up\_proj}, \texttt{down\_proj}) and maintain ephemeral per-request rank-$r$ compensators updated strictly from verified committed tokens, via either pre-solved ridge regression (\texttt{VECD-Dual}, zero inversion at draft) or diversity-gated two-pass Classical Gram-Schmidt orthogonal online LoRA (\texttt{VECD-GS}, zero inversion at both verify and draft). A fused dual-output Triton verification kernel computes exact same-input quantization residuals in registers from a single BF16 weight load.
  \item \textbf{Calibration-Free Dynamic Tiered Precision.} Under a strict equal-bit budget with zero offline calibration, we formulate a general dynamic precision allocation framework along routing ranks (\texttt{Rank-Dyn}) and speculative step depths (\texttt{Step-Taper}), and demonstrate its zero-calibration composition with lightweight \texttt{VECD-MoE}.
\end{itemize}

\section{Related Work}
\label{sec:related}

\paragraph{Post-Training Quantization and MoE Compression.}
General LLM PTQ mitigates weight quantization error via Hessian-guided rounding \citep{frantar2023gptq}, activation-aware scaling \citep{lin2024awq}, outlier isolation \citep{dettmers2022llmint8,xiao2023smoothquant}, or Hadamard/orthogonal rotations \citep{ashkboos2024quarot,liu2025spinquant}. Static low-rank residual methods such as LQER \citep{zhang2024lqer} attach offline SVD adapters that permanently enlarge stored weights. For MoE models, MoEQuant \citep{hu2025moequant}, EAQuant \citep{fu2025eaquant}, and ProQuant \citep{chen2026proquant} advance offline calibration and static per-expert precision assignment. Unlike all offline PTQ methods, \texttt{VECD-MoE} operates online without calibration data, adds zero permanent bits, and composes orthogonally on top of rotated, clipped, or mixed-precision weights.

\paragraph{Speculative and MoE Self-Speculative Decoding.}
Speculative decoding \citep{leviathan2023fast,chen2023accelerating} guarantees exact target sampling via parallel verification; auxiliary-head and online-distillation approaches \citep{cai2024medusa,liu2024online} rely on extra draft parameters or gradient updates. Self-speculative decoding eliminates separate draft networks through layer skipping \citep{zhang2024draftverify} or quantization: QSpec \citep{zhao2025qspec} shares full-precision target KV caches during quantized drafting, QuantSpec \citep{tiwari2025quantspec} introduces hierarchical quantized KV caches, BitNest \citep{yang2026bitnest} nests draft bit-planes inside target weights, and OPQSpec \citep{ma2026opqspec} optimizes offline outlier-preserved mixed-precision allocation alongside parallel pre-verification. In MoE-specific speculative systems, Specter \citep{wang2025moespeq}, S2-MoE \citep{huang2026s2moe}, and EcoSpec \citep{xie2026ecospec} overlap quantized drafting with expert offloading or trade expert count against verification cost. None leverage target verification outputs inside MoE routing cones to cancel quantized expert error online without training or extra permanent weights.

\section{Diagnostic Analysis}
\label{sec:diag}

To identify why low-bit MoE self-speculative decoding loses accepted tokens, we conduct a component-level diagnostic study on \granite{} \citep{granite2024granite31} (32 MoE layers, $E=40$ experts, top-$k=8$, $\gamma=6$, $T=0.0$, strict lossless rejection). Following \citet{zhao2025qspec,wang2025moespeq}, only routed expert projections (\texttt{gate\_up\_proj} and \texttt{down\_proj}) use symmetric group-128 RTN; routers, attention, embeddings, norms, and KV caches remain BF16. Four empirical findings (\cref{fig:xray}) motivate our design:

\begin{figure*}[t]
  \centering
  \includegraphics[width=0.96\textwidth]{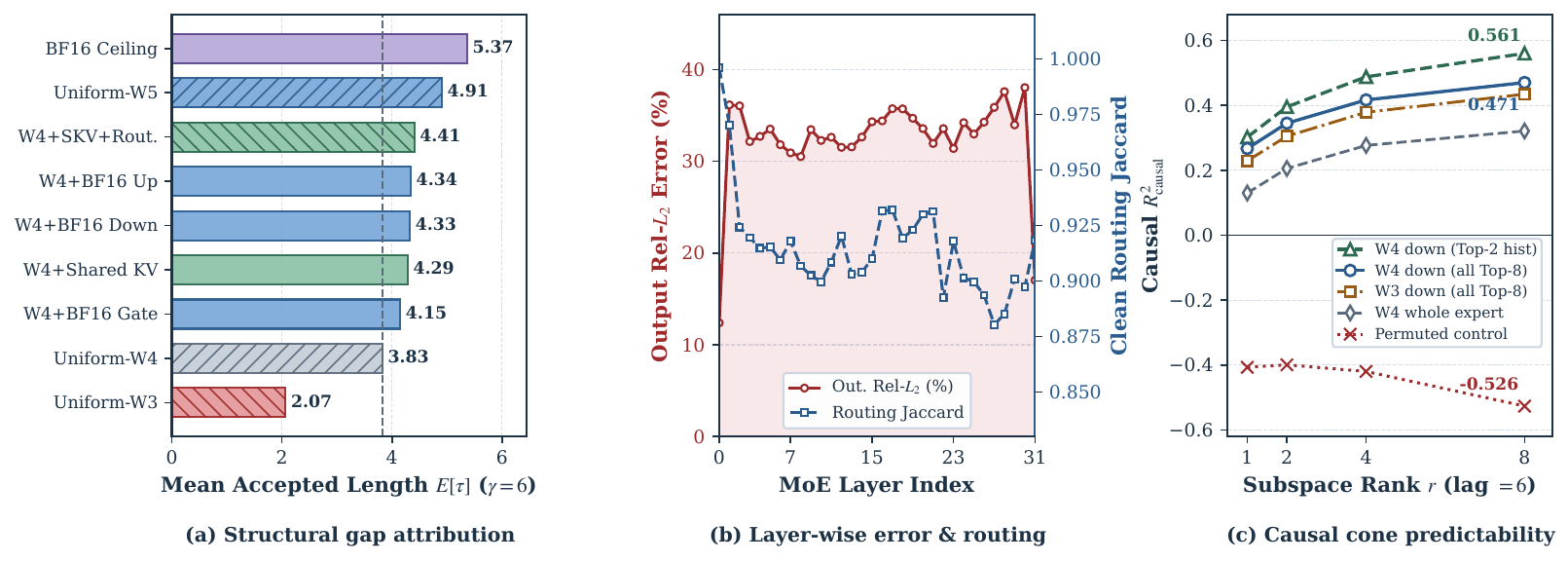}
  \caption{Empirical X-ray on \granite{} ($\gamma=6$, $T=0.0$). \textbf{(a)} Structural oracle attribution: after sharing target BF16 KV (\texttt{W4+Shared KV}, $4.29$), a 32-layer exact Target Routing Oracle adds only $+0.12$ ($4.41$), leaving $\sim 90\%$ of the gap to BF16 ($5.37$) in expert output error. \textbf{(b)} MoE output relative $L_2$ error ($30.5\%$--$38.0\%$ across layers 1--30) vs.\ clean routing Jaccard. \textbf{(c)} Causal error predictability at verification lag $=6$: within-cone ridge regression explains up to $R^2_{\mathrm{causal}}=0.471$ (all top-8) and $0.561$ (top-2 with history) of \texttt{down\_proj} error vs.\ permuted negative control $R^2 \le -0.30$.}
  \label{fig:xray}
\end{figure*}

\paragraph{1. Expert numerical error dominates over routing error.}
Uniform 4-bit RTN lowers $E[\tau]$ from $5.37$ (BF16) to $3.83$ (W5 reaches $4.91$; W3 collapses to $2.07$). Sharing verified target BF16 KV caches lifts W4 by $+0.46$ ($4.29$), but adding a full 32-layer exact \emph{Target Routing Oracle} adds only $+0.12$ ($4.41$). Restoring individual projections or layer blocks yields smooth, distributed gains ($+0.30$ to $+0.52$; \cref{fig:xray}a), consistent with layer-wise MoE relative $L_2$ error sitting uniformly at $30.5\%$--$38.0\%$ across layers 1--30 (\cref{fig:xray}b). Recovering acceptance therefore requires cancelling expert numerical error across all layers.

\paragraph{2. Rejections concentrate at narrow logit boundaries.}
Across W4 rejection events, median top-1 vs.\ top-2 draft logit margin is $4.125$ on accepted tokens versus $0.375$ on rejected tokens ($11\times$ separation), with $69.3\%$ of rejected target tokens ranked 2nd in the draft logits ($89.3\%$ top-3, $97.1\%$ top-5). Even modest expert error reduction therefore flips marginal rank-2 errors back to acceptance.

\paragraph{3. Prompt-to-prompt expert shift vs.\ within-token concentration.}
Cross-prompt Top-12 expert Jaccard is only $0.463$ (local top-12 covers $64.6\%$ of activations vs.\ $57.2\%$ globally), limiting offline static bit allocation. Conversely, per-token squared routing energy concentrates heavily in top-ranked experts: $(g_{(1)}^2+g_{(2)}^2)/\sum_{j=1}^8 g_{(j)}^2 = 0.542$ (vs.\ $0.250$ uniform). Keeping each token's dynamic top-2 experts in BF16 yields $+0.594$ on W4 ($4.422$) versus $+0.287$ for random-2 BF16 ($4.115$)---a $+0.307$ pure routing-rank advantage---and rescues W3 by $+1.364$ ($3.430$).

\paragraph{4. Errors are causally predictable inside MoE routing cones.}
Lag-1 temporal residual cosine across consecutive tokens is weak ($0.05$--$0.22$), ruling out simple bias smoothing. However, conditioning on each expert's routed input within a prompt at verification lag $=6$ (causal window $s \le t-6$, strict per-prompt reset), rank-$r$ ridge projection explains up to $R^2_{\mathrm{causal}}=0.471$ of W4 \texttt{down\_proj} error across all top-8 hits ($0.561$ on top-2 hits with history; $0.435$ on W3; \cref{fig:xray}c), whereas cross-expert permutation drives $R^2 \le -0.30$, confirming an operator-specific low-rank signal inside each routing cone.

\section{Methodology}
\label{sec:method}

\subsection{Preliminaries}
\label{sec:prelim}

In lossless speculative decoding \citep{leviathan2023fast,chen2023accelerating}, a quantized draft $\hat{q}$ proposes $\gamma$ tokens $\tilde{x}_{1:\gamma}$ and the BF16 target $p$ evaluates all $\gamma+1$ positions in parallel, accepting $\tilde{x}_j$ with probability $\min(1, p_j(\tilde{x}_j)/\hat{q}_j(\tilde{x}_j))$ for $T>0$ (or exact argmax match for $T=0$) and sampling a target correction on first rejection. Single-token acceptance satisfies $a(p,\hat{q}) = 1 - \operatorname{TV}(p,\hat{q})$, tying draft-target TV and KL divergence directly to $E[\tau]$ \citep{ma2026opqspec}.

Each MoE layer $l$ routes hidden state $x \in \mathbb{R}^H$ via router $R_l$ to top-$k$ experts $\mathcal{I}_l(x)=\operatorname{TopK}(R_l x)$ with normalized weights $g_{l,e}(x)$, computing $\mathrm{MoE}_l(x)=\sum_{e\in\mathcal{I}_l(x)} g_{l,e}(x) f_{l,e}(x)$, where each SwiGLU expert consists of two linear projections:
\begin{equation}
  \begin{aligned}
    [g;\, u] &= W^{\mathrm{gu}}_{l,e} x, \qquad z = \mathrm{SiLU}(g)\odot u, \\
    f_{l,e}(x) &= W^{\mathrm{dn}}_{l,e} z.
  \end{aligned}
  \label{eq:swiglu}
\end{equation}
For a fixed low-bit quantizer $\mathcal{Q}(\cdot)$, denote $W_Q = \mathcal{Q}(W)$ and exact quantization error $\Delta W = W - W_Q$.

\subsection{Online Verification-Elicited Compensation (\texttt{VECD-MoE})}
\label{sec:vecd}

\paragraph{Routing-Cone Geometry and SwiGLU Dual-Linear Split.}
Expert $(l,e)$ receives inputs exclusively inside its routing cone $\mathcal{C}_{l,e}=\{x : e \in \operatorname{TopK}(R_l x)\}$, causing same-prompt activations to align directionally (mean maximum causal cosine $0.59$--$0.65$). Letting $\Pi_{\mathcal{S}}$ be the orthogonal projector onto the subspace $\mathcal{S}_{l,e}$ spanned by verified past inputs to a linear map $W$, the quantization residual decomposes as
\begin{equation}
  \Delta W x = \underbrace{\Delta W \Pi_{\mathcal{S}} x}_{\text{exact on }\mathcal{S}_{l,e}} + \Delta W (I - \Pi_{\mathcal{S}}) x,
  \label{eq:cone_decomp}
\end{equation}
which eliminates the entire in-subspace error without permanent extra weight bits (\cref{app:theory}). Because $\mathrm{SiLU}(g)\odot u$ breaks end-to-end linearity while compensating only \texttt{down\_proj} leaves two-thirds of expert weights uncompensated, we decouple every SwiGLU expert into its two \emph{exact linear sub-operators}:
\begin{align}
  [\hat{g}; \hat{u}] &= W^{\mathrm{gu}}_{Q,l,e} x + \hat{e}_{\mathrm{gu}}(x), \qquad \hat{z} = \mathrm{SiLU}(\hat{g}) \odot \hat{u}, \nonumber\\
  \hat{y} &= W^{\mathrm{dn}}_{Q,l,e} \hat{z} + \hat{e}_{\mathrm{dn}}(\hat{z}).
  \label{eq:dual_linear}
\end{align}
Dual-linear decoupling triples live acceptance gains relative to \texttt{down\_proj}-only compensation.

\paragraph{Realization A: Pre-Solved Causal Ridge (\texttt{VECD-Dual}).}
For each sub-operator (\texttt{gate\_up}, \texttt{down}) of expert $(l,e)$, a per-request sliding window holds $k \le r$ verified input-residual pairs $X \in \mathbb{R}^{k \times d_{\mathrm{in}}}, E \in \mathbb{R}^{k \times d_{\mathrm{out}}}$. On commit, we pre-solve the tiny $k \times k$ regularized system ($\rho=10^{-3}$):
\begin{equation}
  W_{\mathrm{out}} = \left(X X^\top + \lambda I_k\right)^{-1} E, \qquad
  \lambda = \rho\,\tfrac{\operatorname{tr}(X X^\top)}{k}.
  \label{eq:ridge}
\end{equation}
At draft time, compensation requires \emph{zero matrix inversion}: $\hat{e}(x) = (x X^\top) W_{\mathrm{out}}$. Our compact configuration \texttt{VECD-Lite} stores $(X,W_{\mathrm{out}})$ in BF16 at rank $r=4$ for the top-4 routed experts per token ($40.0\text{ MB}$ total ephemeral scratchpad across 32 layers, $1.56\%$ of 8-expert W4 weight bandwidth).

\paragraph{Realization B: Inversion-Free Orthogonal Online LoRA (\texttt{VECD-GS}).}
To eliminate matrix solves during verification as well and prevent near-collinear inputs from saturating rank $r$, \texttt{VECD-GS} maintains an orthonormal basis $Q \in \mathbb{R}^{k \times d_{\mathrm{in}}}$ ($QQ^\top = I_k$) and its exact linear error image $B = Q \Delta W^\top$ using diversity-gated two-pass Classical Gram-Schmidt (CGS2). Given verified $(x, d)$ with $d = \Delta W x$ and target slot $s$ (appending for $k<r$ or ring-replacing the oldest slot for $k=r$, keeping rows $Q_{\mathrm{keep}}, B_{\mathrm{keep}}$ excluding $s$), two passes from $(u,v)=(x,d)$ compute
\begin{equation}
  c = Q_{\mathrm{keep}} u, \quad
  u \leftarrow u - Q_{\mathrm{keep}}^\top c, \quad
  v \leftarrow v - B_{\mathrm{keep}}^\top c,
  \label{eq:cgs2}
\end{equation}
and commit $Q[s] \leftarrow u/\|u\|_2$, $B[s] \leftarrow v/\|u\|_2$ iff $\|u\|_2 > \theta \|x\|_2$ ($\theta=0.10$, $\|u\|_2 > 10^{-6}$). Linearity of $\Delta W$ preserves both $QQ^\top=I$ and $B^\top=\Delta W Q^\top$ to machine precision (verified empirically to $2.4\times 10^{-7}$ orthonormality and $5.1\times 10^{-7}$ relative linear error even after full-rank ring replacement), reducing draft compensation to a pure inversion-free online LoRA:
\begin{equation}
  \hat{e}(x) = (x Q^\top) B = \Delta W (Q^\top Q x).
  \label{eq:vecdgs_draft}
\end{equation}

\begin{algorithm}[t]
  \caption{Closed-Loop Dual-Linear \texttt{VECD-MoE}}
  \label{alg:vecd}
  \begin{algorithmic}[1]
    \STATE {\bfseries Input:} Prompt $x_{1:C_0}$, weights $W$, $W_Q$, window $\gamma$, rank $r$, gate $\theta$.
    \STATE Zero per-request ephemeral state $(Q, B, \text{cnt}, \text{ptr}) \leftarrow 0$.
    \STATE Prefill $x_{1:C_0-1}$ in BF16; warm-start $(Q, B)$ on suffix tokens via \cref{eq:cgs2} (or \cref{eq:ridge}).
    \WHILE{generation not finished}
      \STATE {\bfseries Draft ($\gamma$ steps):} Evaluate \cref{eq:dual_linear} with $\hat{e}(x)=(xQ^\top)B$ (or $(xX^\top)W_{\mathrm{out}}$).
      \STATE {\bfseries Fused Verify ($M=\gamma+1$):} Single BF16 weight load emits $y_{\mathrm{BF16}}=Wx_T$ and in-register $\Delta=(W-W_Q)x_T$.
      \STATE Run exact lossless accept/correct $\to \tau+1$ committed tokens.
      \STATE {\bfseries Causal Commit:} Update $(Q, B)$ \emph{only} on the $\tau+1$ committed tokens; discard rejected suffix.
    \ENDWHILE
    \STATE Release ephemeral $(Q, B)$ on request completion.
  \end{algorithmic}
\end{algorithm}

\paragraph{Same-Input Residual Requirement and Fused Single-Read Verification.}
Approximating residuals by reusing draft outputs ($W x_T - W_Q x_D$) injects cross-layer hidden-state drift $W_Q(x_T - x_D)$ and collapses $E[\tau]$ from $3.76$ to $2.27$ (\cref{sec:exp_main}). Computing exact $(W - W_Q)x_T$ via two separate passes nearly doubles verification latency ($1.815\times$). Because small-batch MoE verification ($M=\gamma+1$) is strictly HBM-bandwidth bound, our fused dual-output Triton kernel loads each BF16 tile of $W$ \emph{once}, synthesizes group-128 RTN $W_Q = \mathcal{Q}(W)$ on-the-fly in registers, and outputs both $y_{\mathrm{BF16}}$ and exact $\Delta=(W-W_Q)x_T$ with zero extra HBM weight reads (\cref{alg:vecd}).

\subsection{Calibration-Free Dynamic Tiered Precision}
\label{sec:dynprec}

Orthogonal to online error compensation, we formulate a general calibration-free framework for reallocating an equal average bit budget $\bar{b}$ using runtime routing and speculative-chain signals:

\paragraph{Routing-Rank Tiered Precision (\texttt{Rank-Dyn}).}
Approximating expert quantization MSE at bit-width $b_j$ as $\sigma^2(b_j) \propto 4^{-b_j}$, minimizing total layer output MSE $\sum_{j=1}^k g_{(j)}^2 \sigma^2(b_j)$ subject to $\frac{1}{k}\sum_{j=1}^k b_j = \bar{b}$ yields the reverse-waterfilling schedule
\begin{equation}
  b_j^* = \bar{b} + \log_2\!\left(\frac{g_{(j)}}{\tilde{g}}\right), \qquad \tilde{g} = \Big(\prod_{j=1}^k g_{(j)}\Big)^{1/k}.
  \label{eq:waterfill}
\end{equation}
Because top-ranked experts carry the bulk of squared gate energy, discretizing \cref{eq:waterfill} allocates higher precision to top ranks and lower precision to tail ranks with zero calibration (e.g., $[5,5,5,4,4,3,3,3]$ for $k=8, \bar{b}=4.0$).

\paragraph{Step-Depth Precision Tapering (\texttt{Step-Taper}).}
In a $\gamma$-step draft chain with conditional step acceptance rates $p_1,\dots,p_\gamma$, $E[\tau]=\sum_{m=1}^{\gamma}\prod_{i=1}^m p_i$ has strictly decreasing marginal sensitivity:
\begin{equation}
  \frac{\partial E[\tau]}{\partial p_j} = \Big(\prod_{i<j} p_i\Big)\!\left(1 + \sum_{m=j+1}^{\gamma}\prod_{l=j+1}^{m} p_l\right).
  \label{eq:step_sens}
\end{equation}
Front-loading precision along early draft steps (e.g., $[5,5,4,4,3,3]$ for $\gamma=6, \bar{b}=4.0$) aligns bit expenditure with \cref{eq:step_sens} and composes directly with lightweight \texttt{VECD-MoE} under bit-nested weight layouts \citep{yang2026bitnest}.

\section{Experimental Validation}
\label{sec:exp}

\subsection{Setup}
\label{sec:setup}

We evaluate \granite{} (32 MoE layers, 40 experts top-8, symmetric group-128 RTN on routed experts, BF16 target) on an NVIDIA RTX 4090 using PyTorch 2.11 and Triton 3.6 \citep{tillet2019triton} across disjoint multi-domain bilingual development and held-out evaluation splits ($\gamma=6$, strict lossless rejection with zero cross-prompt state leakage). Alongside \texttt{Uniform-W4/W3}, \texttt{MSE-Clip}, and block-128 \texttt{Hadamard-Clip}, we compare against two out-of-sample (2-fold CV) static 4.0-bit baselines: \texttt{Static-Hotness} (allocation by expert frequency) and \texttt{Static-MP} (frequency-weighted $L_2$ sensitivity allocation inspired by recent MoE PTQ work such as \citet{chen2026proquant}). Closed-loop $E[\tau]$, TV, and KL use simulated RTN quantization (matching real packed \texttt{uint8} INT4 within $9.8\times 10^{-4}$ max error); hardware verification latencies are timed independently on real packed INT4 and BF16 Triton kernels.

\subsection{Main Results and Mechanistic Controls}
\label{sec:exp_main}

\begin{table*}[t]
  \caption{Main comparison on \granite{} ($\gamma=6$, strict $4.000$ permanent weight bits). Static mixed-precision baselines use out-of-sample 2-fold CV. Top: greedy ($T=0.0$) with independent draft KV; middle: greedy with shared target BF16 KV; bottom: lossless stochastic sampling ($T=0.6$, 3 shared RNG seeds).}
  \label{tab:main}
  \vskip 0.03in
  \begin{center}
  \renewcommand{\arraystretch}{0.92}
  \resizebox{\textwidth}{!}{%
  \begin{tabular}{lccccccc}
    \toprule
    \textbf{Method (4.000 Permanent Bits)} & \textbf{KV Mode} & \textbf{$E[\tau]\uparrow$} & \textbf{$\Delta$ vs Uni.} & \textbf{$\Delta$ vs Static-MP} & \textbf{Mean TV$\downarrow$} & \textbf{Mean KL$\downarrow$} & \textbf{Scratchpad / Role} \\
    \midrule
    \texttt{Uniform-W4 RTN} ($T=0.0$) & Draft KV & 3.760 & +0.000 & $-$0.472 & 0.106 & 0.104 & 0 MB \\
    \texttt{Static-Hotness} (OOS) & Draft KV & 3.706 & $-$0.054 & $-$0.526 & 0.114 & 0.130 & 0 MB \\
    \texttt{Static-MP} (OOS) & Draft KV & 4.232 & +0.472 & +0.000 & 0.092 & 0.081 & 0 MB \\
    \midrule
    \texttt{VECD-MoE} (\texttt{down}-only, $r=8$) & Draft KV & 3.911 & +0.151 & $-$0.321 & --- & --- & Single-linear ablation \\
    \rowcolor{vecdhl} \texttt{VECD-Lite} ($r=4$, Top-4, BF16) & Draft KV & 4.415 & +0.655 & +0.183 & --- & --- & \textbf{40.0 MB} (1.56\% W4 BW) \\
    \texttt{VECD-Dual} ($r=16$, FP32) & Draft KV & 4.383 & +0.623 & +0.152 & 0.073 & 0.051 & 322.6 MB (\textbf{KL $-$50.5\%}) \\
    \rowcolor{vecdhl} \texttt{VECD-Dual} ($r=16$, BF16) & Draft KV & \textbf{4.459} & \textbf{+0.699} & \textbf{+0.227} & --- & --- & 161.4 MB \\
    \rowcolor{vecdsoft} \texttt{VECD-Dual} ($r=16$) + \texttt{Static-MP} & Draft KV & \textbf{4.605} & \textbf{+0.845} & \textbf{+0.374} & \textbf{0.068} & \textbf{0.051} & Orthogonal stacking \\
    \textit{Permuted / Layer-Pooled / Draft-Reuse} & Draft KV & 3.464 / 4.015 / 2.268 & $-$0.296 / +0.255 / $-$1.492 & --- & --- & --- & Causal / Cone / Drift ctrls \\
    \midrule
    \texttt{Uniform-W4} / \texttt{Static-MP} ($T=0.0$) & Shared KV & 4.299 / 4.285 & +0.000 / $-$0.014 & +0.014 / +0.000 & --- / 0.074 & --- / 0.057 & Target BF16 KV \\
    \rowcolor{vecdhl} \texttt{VECD-Lite} / \texttt{VECD-Dual} ($r=16$) & Shared KV & 4.548 / \textbf{4.628} & +0.249 / \textbf{+0.329} & +0.263 / \textbf{+0.343} & --- & --- & 40 MB / > Routing Oracle \\
    \rowcolor{vecdsoft} \texttt{VECD-Dual} ($r=16$) + \texttt{Static-MP} & Shared KV & \textbf{4.824} & \textbf{+0.525} & \textbf{+0.539} & \textbf{0.062} & \textbf{0.042} & Stacked w/ Shared KV \\
    \midrule
    \texttt{Uniform-W4} / \texttt{Static-MP} ($T=0.6$) & Draft KV & 3.992$\pm$.06 / 4.152$\pm$.09 & +0.000 / +0.161 & $-$0.161 / +0.000 & .112 / .099 & .166 / .140 & 3 shared RNG seeds \\
    \rowcolor{vecdhl} \texttt{VECD-Dual} ($r=16$) / + \texttt{Static-MP} & Draft KV & \textbf{4.509$\pm$.10} / \textbf{4.568$\pm$.10} & \textbf{+0.518} / \textbf{+0.577} & \textbf{+0.357} / \textbf{+0.416} & \textbf{.078} / .079 & \textbf{.086} / .098 & 3/3 wins (\textbf{KL $-$47.8\%}) \\
    \bottomrule
  \end{tabular}%
  }
  \end{center}
  \vskip -0.06in
\end{table*}

\begin{figure*}[t]
  \centering
  \includegraphics[width=0.96\textwidth]{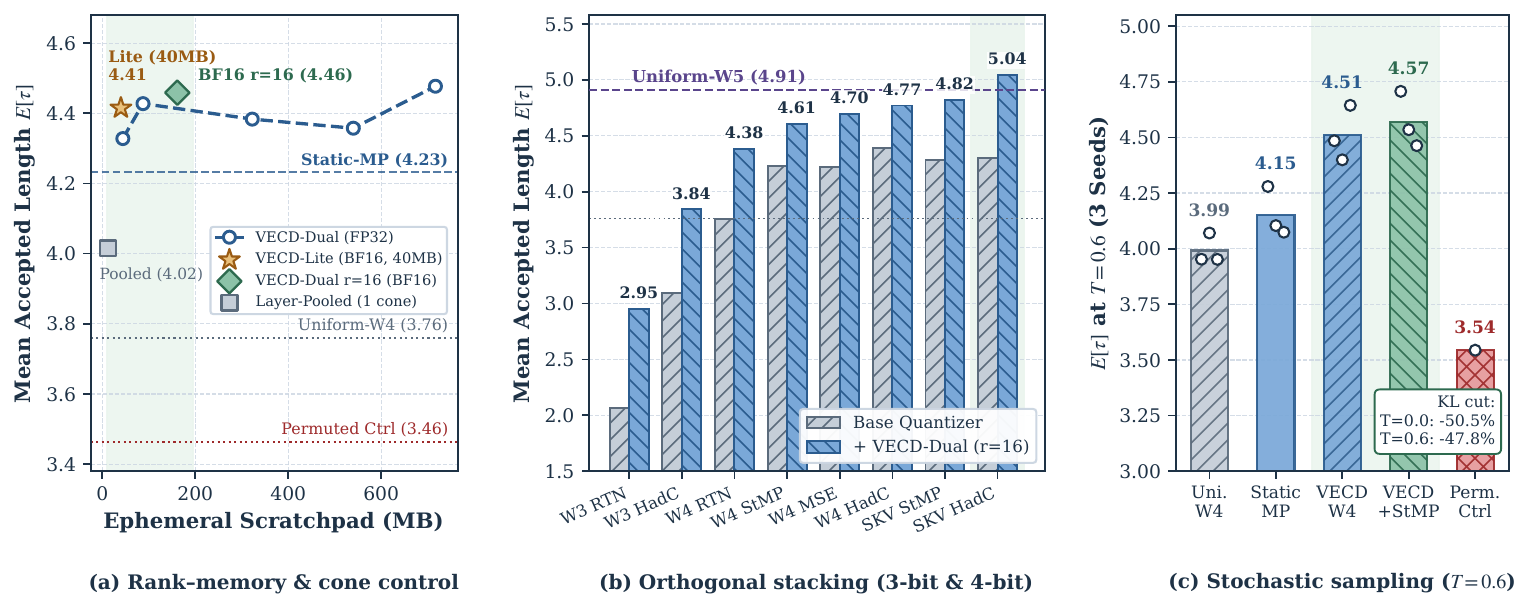}
  \caption{Core empirical validation on \granite{}. \textbf{(a)} Rank--memory Pareto (\texttt{VECD-Lite} at 40 MB reaches $4.415$) vs.\ single-cone layer-pooled ($4.015$) and permuted controls ($3.464$). \textbf{(b)} Orthogonal stacking across 3-bit and 4-bit quantizers: 4-bit Hadamard-Clip + VECD (Shared KV) reaches $5.042$ (> uniform W5, $4.908$) and 3-bit Hadamard-Clip + VECD reaches $3.842$ (> uniform W4, $3.760$). \textbf{(c)} Stochastic $T=0.6$ across 3 shared RNG seeds (dots; KL $-47.8\%$).}
  \label{fig:main_comp}
\end{figure*}

\cref{tab:main} and \cref{fig:main_comp} summarize our core results:
\begin{itemize}\itemsep2pt\parskip0pt\topsep2pt
  \item \textbf{Dual-linear compensation and compact memory Pareto.} Decoupling both SwiGLU maps lifts $E[\tau]$ to $4.459$ in BF16 ($+0.699$ vs.\ W4, $+0.227$ vs.\ \texttt{Static-MP}), while 40-MB \texttt{VECD-Lite} ($r=4$, Top-4, BF16) attains $4.415$ ($+0.655$). With shared target KV caches, \texttt{VECD-Dual} climbs to $4.628$ (surpassing the 32-layer Target Routing Oracle at $4.408$) and reaches $4.824$ when stacked onto \texttt{Static-MP}.
  \item \textbf{Distribution alignment and mechanistic controls.} \texttt{VECD-Dual} cuts Mean KL by $50.5\%$ ($0.104 \to 0.051$) at $T=0.0$ and $47.8\%$ ($0.166 \to 0.086$) at $T=0.6$ (winning all 3 shared RNG seeds with zero overlap). All three mechanistic controls verify our formulation: permuting errors across experts degrades acceptance to $3.464$ ($-0.296$); collapsing experts into one layer-pooled cone recovers only $+0.255$ ($2.7\times$ smaller, confirming the MoE routing-cone advantage); and reusing draft outputs collapses to $2.268$, confirming the necessity of exact same-input residuals.
\end{itemize}

\subsection{Orthogonal Stacking, Dynamic Precision, and Held-Out Generalization}
\label{sec:exp_synergy}

\begin{table}[t]
  \caption{Orthogonal quantizer stacking, 3-bit rescue, calibration-free dynamic precision, and held-out unseen prompt evaluation ($\gamma=6$).}
  \label{tab:synergy}
  \vskip 0.03in
  \begin{center}
  \renewcommand{\arraystretch}{0.92}
  \resizebox{\columnwidth}{!}{%
  \begin{tabular}{lcccc}
    \toprule
    \textbf{Setting / Method} & \textbf{Bits} & \textbf{Base} & \textbf{Ours} & \textbf{$\Delta$} \\
    \midrule
    \multicolumn{5}{l}{\textit{Orthogonal Quantizer Stacking \& 3-Bit Rescue (\texttt{VECD-Dual})}} \\
    \texttt{W4 MSE-Clip} / \texttt{HadClip} (Draft KV) & 4.0 & 4.222 / 4.391 & \textbf{4.698} / \textbf{4.771} & +0.476 / +0.380 \\
    \rowcolor{vecdsoft} \texttt{W4 HadClip} (Shared KV) & 4.0 & 4.299$^\dagger$ & \textbf{5.042} & \textbf{+0.743} \\
    \texttt{W3 RTN} / \texttt{W3 HadClip} (Draft KV) & 3.0 & 2.066 / 3.091 & \textbf{2.951} / \textbf{3.842} & \textbf{+0.885} / \textbf{+0.751} \\
    Long prompts (174 tok): W4 $\to$ \texttt{VECD} ($r32$) & 4.0 & 3.620 & \textbf{4.395} & \textbf{+0.774} \\
    \midrule
    \multicolumn{5}{l}{\textit{Calibration-Free Dynamic Tiered Precision (Strict 4.000 Avg Bits)}} \\
    \texttt{Step-Taper} \texttt{[5,5,4,4,3,3]} & 4.0 & 3.760 & \textbf{4.122} & +0.362 \\
    \texttt{Rank-Dyn} \texttt{[5,5,5,4,4,3,3,3]} & 4.0 & 3.760 & \textbf{4.167} & +0.407 \\
    \rowcolor{vecdhl} \texttt{Rank-Dyn} + \texttt{VECD-Lite} (40 MB) & 4.0 & 3.760 & \textbf{4.447} & \textbf{+0.687} \\
    \midrule
    \multicolumn{5}{l}{\textit{Held-Out Unseen Prompts (Zero Overlap, $n=16$, Draft KV)}} \\
    Greedy W4: \texttt{VECD-Dual} ($r4$) / \texttt{VECD-GS} ($r8$) & 4.0 & 3.634 & \textbf{4.080} / 4.058 & +0.446 / +0.425 \\
    Greedy W3: \texttt{VECD-Dual} ($r4$, 13/16 wins) & 3.0 & 1.993 & \textbf{2.544} & \textbf{+0.551} \\
    \rowcolor{vecdhl} Stochastic $T=0.6$: \texttt{VECD-GS} ($r16$, vs W4) & 4.0 & 3.807 & \textbf{4.322} & \textbf{+0.515} \\
    \rowcolor{vecdsoft} Stochastic $T=0.6$: \texttt{VECD-GS} + \texttt{Static-MP} & 4.0 & 3.906 & \textbf{4.436} & \textbf{+0.530} \\
    \bottomrule
  \end{tabular}%
  }
  \end{center}
  \vskip -0.04in
  {\scriptsize $^\dagger$Baseline is \texttt{Uniform-W4} (Shared KV); \texttt{W4 HadClip + VECD} ($5.042$) exceeds \texttt{Uniform-W5} ($4.908$). Held-out $T=0.6$ \texttt{VECD-GS} wins 13/16 prompts vs.\ \texttt{Static-MP} (paired 95\% bootstrap CI $[+0.166, +0.870]$).}
\end{table}

\cref{tab:synergy} and \cref{fig:dyn_ver}a establish three additional properties:
\begin{itemize}\itemsep2pt\parskip0pt\topsep2pt
  \item \textbf{Orthogonal stacking and 3-bit rescue.} Stacking \texttt{VECD-Dual} onto \texttt{W4 Hadamard-Clip} with shared KV reaches \textbf{5.042}, outperforming uniform 5-bit RTN ($4.908$) at $20\%$ lower bit width. At 3 bits, \texttt{VECD-Dual} lifts \texttt{W3 Hadamard-Clip} to \textbf{3.842}, surpassing 4-bit \texttt{Uniform-W4} ($3.760$). Longer prompts (mean $174$ vs.\ $73$ tokens) further widen the margin to $+0.774$.
  \item \textbf{Calibration-free dynamic precision.} Both \texttt{Step-Taper} ($4.122$, $+0.362$) and \texttt{Rank-Dyn} ($4.167$, $+0.407$) substantially beat \texttt{Static-Hotness} ($3.706$) with zero calibration; composing \texttt{Rank-Dyn} with 40-MB \texttt{VECD-Lite} attains \textbf{4.447} ($+0.687$) at strict $4.000$ average bits.
  \item \textbf{Held-out unseen generalization.} On disjoint unseen prompts, \texttt{VECD-Dual} ($r=4$) and \texttt{VECD-GS} ($r=8$) outperform both W4 ($3.634$) and \texttt{Static-MP} ($3.930$) under greedy decoding, rescue W3 by $+0.551$ (13/16 wins), and achieve statistically significant stochastic ($T=0.6$) gains: \texttt{VECD-GS} ($r=16$) reaches $4.322$ ($+0.515$ vs.\ W4, $+0.416$ vs.\ \texttt{Static-MP}, 13/16 wins) and $4.436$ stacked ($+0.530$, 13/16 wins), while all permuted controls remain strictly below baseline.
\end{itemize}

\subsection{Fused Verification Kernel and Overhead Analysis}
\label{sec:exp_triton}

\begin{figure*}[t]
  \centering
  \includegraphics[width=0.94\textwidth]{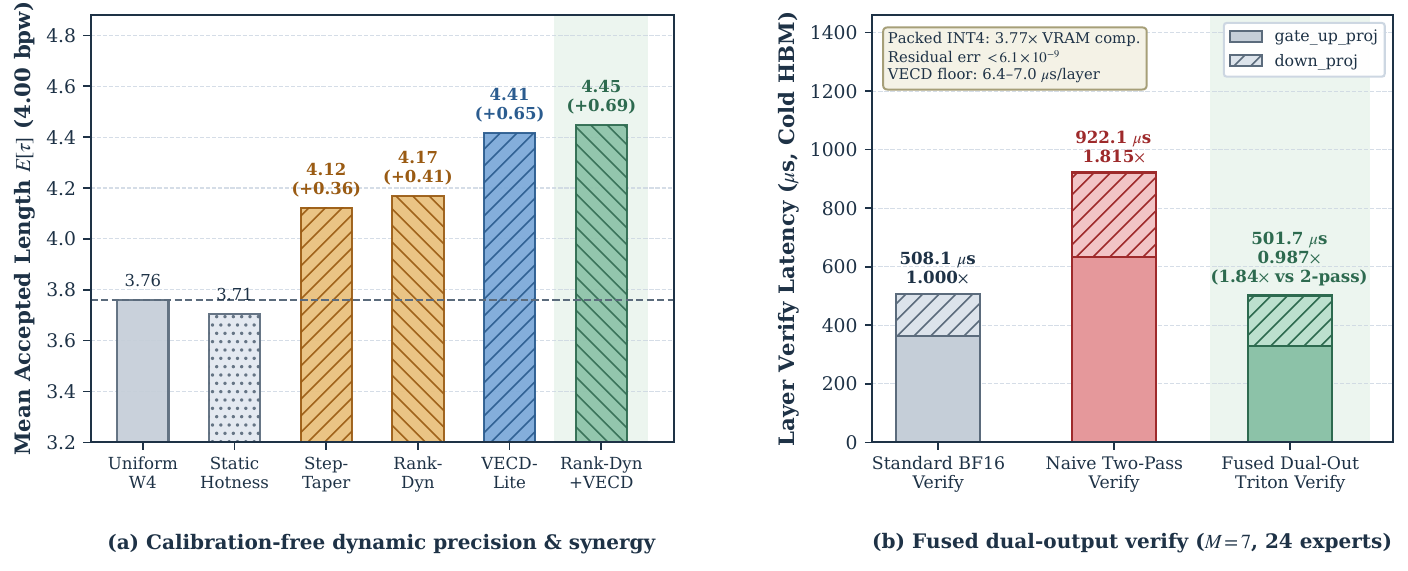}
  \caption{\textbf{(a)} Calibration-free dynamic tiered precision (\texttt{Step-Taper}, \texttt{Rank-Dyn}) and zero-calibration composition with 40-MB \texttt{VECD-Lite} at strict $4.000$ average bits. \textbf{(b)} RTX 4090 layer-0 verification microbenchmark (real \granite{} weights, cold HBM pool $>72\text{ MB}$ L2, $M=7$, 24 unique experts): our single-read fused dual-output Triton kernel runs in $501.7\,\mu\text{s}$ ($0.987\times$ standard BF16 verify; $1.84\times$ faster than naive two-pass).}
  \label{fig:dyn_ver}
\end{figure*}

To verify the hardware feasibility of exact same-input residual extraction, we benchmark real packed \texttt{uint8} INT4 weights (group-128 scales/zeros) and our fused dual-output Triton verification kernel on real \granite{} layer-0 weights on an RTX 4090 (cold HBM weight pool $>72\text{ MB}$ L2, 5 median trials $\times$ 200 reps; \cref{fig:dyn_ver}b):
\begin{itemize}\itemsep2pt\parskip0pt\topsep2pt
  \item \textbf{Packing fidelity:} Real packed INT4 achieves $3.765\times$ VRAM compression ($188.7 \to 50.1\text{ MB}$/layer) with max absolute error $\le 9.77\times 10^{-4}$ against simulated RTN.
  \item \textbf{Zero-overhead fused verification:} Naive two-pass residual computation raises layer verification time from $508.1\,\mu\text{s}$ (standard BF16) to $922.1\,\mu\text{s}$ ($1.815\times$). Our single-read fused Triton kernel emits both $y_{\mathrm{BF16}}$ and exact $\Delta=(W_{\mathrm{BF16}}-W_Q)x_T$ (max absolute error $4.66\times 10^{-9}$ for \texttt{gate\_up}, $6.05\times 10^{-9}$ for \texttt{down}) in \textbf{501.7 $\mu$s}---\textbf{0.987$\times$} standard BF16 verify and \textbf{1.84$\times$} faster than two-pass.
  \item \textbf{Low ephemeral memory and compute floor:} At draft time, \texttt{VECD-Lite} requires only $40.0\text{ MB}$ of ephemeral per-request scratchpad ($1.56\%$ of 8-expert W4 weight traffic), with an isolated CUDA-Graph BF16 compute floor of $6.4$--$7.0\,\mu\text{s}$/layer. Integrating vectorized Marlin-style INT4 dequantization \citep{frantar2025marlin} with fused low-rank draft kernels for end-to-end tokens/second serving is part of ongoing systems development.
\end{itemize}

\section{Conclusion and Future Work}
\label{sec:conclusion}

We diagnosed why quantized MoE self-speculative decoding suffers severe acceptance degradation---layer-wide numerical expert error coupled with strong cross-prompt expert shift---and proposed two calibration-free runtime mechanisms. Online verification-elicited dual-linear compensation (\texttt{VECD-MoE} / \texttt{VECD-GS}) exploits MoE routing-cone geometry and free target verification signals to halve draft-target KL divergence, beat out-of-sample static mixed-precision baselines across greedy and stochastic decoding, stack orthogonally onto stronger 3-bit and 4-bit quantizers, and acquire exact residuals at $0.987\times$ standard BF16 verification latency via a single-read fused Triton kernel. Complementarily, routing-rank and step-depth dynamic tiered precision provide calibration-free equal-budget gains that compose cleanly with lightweight online compensation. Future work will broaden validation across diverse MoE architectures (top-2 and shared-expert families) and public long-horizon benchmarks, introduce regularized rank adaptation for \texttt{VECD-GS}, and complete single-kernel draft fusion for end-to-end wall-clock acceleration.

\bibliographystyle{plainnat}
\bibliography{references}

\newpage
\appendix
\onecolumn

\section{Theoretical Justification and Step-Depth Acceptance Profiles}
\label{app:theory}

\begin{proposition}[Routing-Cone Subspace Error Contraction]
  Let $W \in \mathbb{R}^{d_{\mathrm{out}}\times d_{\mathrm{in}}}$ be a linear expert sub-operator with quantization error $\Delta W = W - W_Q$. Suppose an orthonormal basis $Q \in \mathbb{R}^{r \times d_{\mathrm{in}}}$ ($Q Q^\top = I_r$) satisfies the linear invariant $B = Q \Delta W^\top$, and define the compensated draft operator $\hat{W}_Q = W_Q + B^\top Q$. Then for any draft input $x \in \mathbb{R}^{d_{\mathrm{in}}}$,
  \begin{equation}
    \|W x - \hat{W}_Q x\|_2 = \|\Delta W (I - Q^\top Q) x\|_2 \le \|\Delta W\|_2\, \sin\angle(x, \operatorname{row}(Q))\, \|x\|_2.
  \end{equation}
\end{proposition}
\begin{proof}
  Substituting $B^\top Q = \Delta W Q^\top Q$ yields $W x - \hat{W}_Q x = (W - W_Q - \Delta W Q^\top Q)x = \Delta W (I - Q^\top Q)x$. Because $I - Q^\top Q$ is the orthogonal projector onto $\operatorname{row}(Q)^\perp$, we have $\|(I - Q^\top Q)x\|_2 = \sin\angle(x, \operatorname{row}(Q)) \|x\|_2$, and operator-norm submultiplicativity gives the bound.
\end{proof}

Because MoE routing confines inputs to expert $e$ within the polyhedral cone $\mathcal{C}_{l,e}$, $\sin\angle(x, \operatorname{row}(Q))$ is substantially smaller than in a dense feed-forward layer (corroborated by the $2.7\times$ gain advantage of per-expert cones over the layer-pooled control in \cref{tab:main}). By \citet{ma2026opqspec}, single-token acceptance error is bounded by $|a(p,\hat{q}) - a(p,q)| \le \operatorname{TV}(q,\hat{q})$, and Pinsker's inequality links $\operatorname{TV}(p,\hat{q}) \le \sqrt{\frac{1}{2} D_{\mathrm{KL}}(p\|\hat{q})}$; cutting $D_{\mathrm{KL}}$ in half directly translates into longer accepted draft runs.

\paragraph{Step-Depth Conditional Acceptance Profiles.}
\cref{tab:step_profiles} reports per-step conditional acceptance probabilities $p_1,\dots,p_6$ under a strict $4.000$-bit budget. Consistent with \cref{eq:step_sens}, \texttt{Step-Taper [5,5,4,4,3,3]} strongly boosts early steps ($p_1: 0.858 \to 0.894$, $p_2: 0.890 \to 0.949$) in exchange for modest late-step reductions, producing a $+0.362$ net $E[\tau]$ gain, whereas \texttt{VECD-Dual} elevates acceptance uniformly across all six positions ($p_1\dots p_6 \ge 0.900$).

\begin{table}[h]
  \caption{Per-step conditional acceptance probabilities $p_1,\dots,p_6$ ($T=0.0$, Draft KV, strict $4.000$ avg bits).}
  \label{tab:step_profiles}
  \vskip 0.04in
  \begin{center}
  \begin{small}
  \begin{tabular}{lccccccc}
    \toprule
    \textbf{Method} & \textbf{$E[\tau]$} & \textbf{$p_1$} & \textbf{$p_2$} & \textbf{$p_3$} & \textbf{$p_4$} & \textbf{$p_5$} & \textbf{$p_6$} \\
    \midrule
    \texttt{Uniform-W4 RTN} & 3.7600 & 0.8582 & 0.8898 & 0.8398 & 0.8902 & 0.9079 & 0.8913 \\
    \texttt{Step-Taper} \texttt{[5,5,4,4,3,3]} & 4.1224 & 0.8939 & \textbf{0.9493} & 0.8873 & 0.9116 & 0.8061 & 0.7970 \\
    \texttt{Rank-Dyn} \texttt{[5,5,5,4,4,3,3,3]} & 4.1673 & 0.9163 & 0.8957 & 0.8676 & 0.8927 & \textbf{0.9416} & 0.9028 \\
    \texttt{VECD-Dual} ($r=16$, W4 RTN) & 4.3833 & 0.9000 & 0.9393 & 0.9000 & 0.9270 & 0.9264 & 0.9267 \\
    \texttt{VECD-Dual} ($r=16$) + \texttt{W4 HadClip} & \textbf{4.7706} & \textbf{0.9312} & \textbf{0.9604} & \textbf{0.9275} & 0.9213 & \textbf{0.9627} & \textbf{0.9416} \\
    \bottomrule
  \end{tabular}
  \end{small}
  \end{center}
\end{table}

\end{document}